\documentclass[letterpaper,10pt,conference]{ieeeconf}
\IEEEoverridecommandlockouts
\usepackage[T1]{fontenc}
\usepackage[utf8]{inputenc}
\usepackage{mathptmx}
\usepackage{amsmath,amssymb,bm}
\usepackage{graphicx}
\usepackage{booktabs,multirow,array}
\usepackage{balance}
\usepackage{cite}
\usepackage{url}
\usepackage{capt-of}
\usepackage[hidelinks]{hyperref}
\hypersetup{
  pdftitle={I Cam See You: Tell Once, Monitor with a Single Policy},
  pdfauthor={Minjae Kwon, Taewan Cho, Woojin Kim, Andrew Jaeyong Choi},
  pdfsubject={Language-commissioned multi-camera observation with stored PTZ references},
  pdfkeywords={PTZ cameras, vision-language models, multi-camera assignment, factory monitoring, visual servoing},
  pdflang={en-US}
}
\graphicspath{{figures/}}

\title{\LARGE\bf I Cam See You:\\Tell Once, Monitor with a Single Policy}
\author{Minjae Kwon$^{1}$, Taewan Cho$^{1}$, Woojin Kim$^{2}$, and Andrew Jaeyong Choi$^{1,*}$\\[0.8ex]
{\normalsize $^{1}$School of Computing, iRASC Lab., Gachon University}\\[0.2ex]
{\normalsize $^{2}$Department of Electronic Engineering, Namseoul University}\\[0.3ex]
{\small\texttt{\{minmj0815, taewan2002, andrewjchoi\}@gachon.ac.kr, crayon922@nsu.ac.kr}}%
\thanks{\protect\raggedright $^{*}$Corresponding author: Andrew Jaeyong Choi.}%
}
\IEEEaftertitletext{%
\begin{minipage}{\textwidth}
\centering
\includegraphics[width=\textwidth]{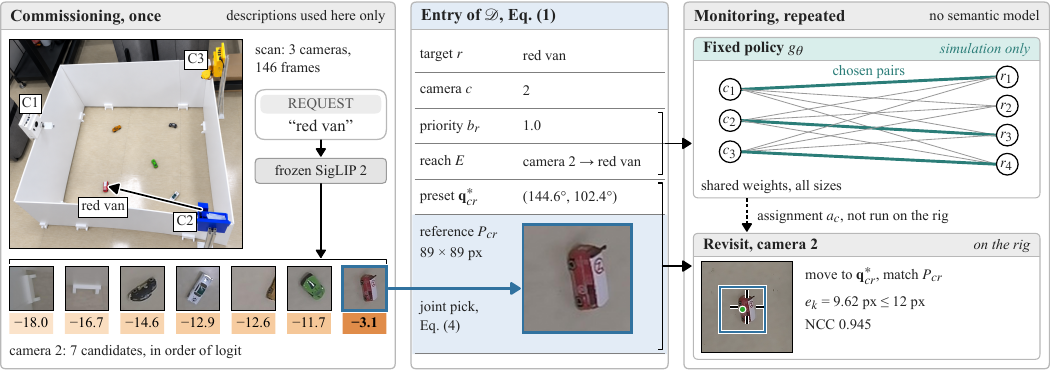}
\captionof{figure}{\textbf{Overview.} Commissioning runs once: three PTZ cameras scan the rig, frozen SigLIP~2 scores each request against a camera's candidates (camera~2's seven, in order of logit), and the joint pick (Eq.~(\ref{eq:assignment})) is stored as the reference patch of an entry of $\mathcal D$ (Eq.~(1)) with its measured preset. Monitoring reads only $\mathcal D$: priorities and reach feed one fixed policy, tested on generated graphs only, while presets and references drive recorded revisits on the rig. Physical reference revisits and numerical policy evaluations provide separate evidence. Teal: simulation only; blue: the selected crop and its stored reference; orange: SigLIP~2 logits; open cross: image center; green dot: a match within the 12-pixel gate. Values are from the camera-2 red-van record.}
\label{fig:pipeline}
\vspace{1em}
\end{minipage}%
}
\begin{document}
\maketitle
\thispagestyle{empty}
\pagestyle{empty}
\begin{abstract}
Repeated monitoring of stationary factory equipment requires turning natural-language requests into reusable multi-camera observation configurations and reliably revisiting selected views. We select targets during initial commissioning with a frozen on-device image--text model, then revisit stored configurations without repeated semantic inference. The key design maintains the correspondence among target identifiers, camera-specific reference patches, and measured presets, reusing the same reference for alignment and export. This connects selected observations to executable configurations without constructing a shared metric map or retraining a model for each target. On an earlier, calibrated three-camera fixture installation, all 30 revisits of 15 camera--target pairs passed the alignment gate with semantic workers stopped. In a separate numerical evaluation, five fixed policies were applied to 60 new graph instances, and actor execution on Jetson was confirmed. Stage-by-stage analysis shows that reference agreement and semantic target selection are distinct verification problems. Together, these tests validate repeatable, language-commissioned views on a calibrated miniature fixture and characterize candidate availability and selection on small 3D-printed equipment models.

\end{abstract}
\section{Introduction}\label{sec:introduction}
``Watch the transformer.'' Repeated factory-equipment inspection calls for views that a PTZ network can revisit. Figure~\ref{fig:pipeline} illustrates this architecture using stationary car miniatures: scan, select a target, store its reference and preset, then use a fixed policy to respond to changing visibility. These views should remain recoverable without repeated language inference or target-specific controller retraining.

Preserving target identity is difficult: three incorrect physical views in our records pass normalized cross-correlation (NCC) of 0.999. Discovery can omit a target, assignment can substitute another object, and reference construction can lose the selection. Accurate alignment cannot resolve these failures.

We preserve selected observations as camera-specific references linked to target identifiers and measured presets, reusing their bytes for alignment and export. A frozen on-device image--text model selects targets during commissioning; subsequent reference revisits require no semantic endpoint. Review is default because structural checks cannot certify identity.

We evaluate physical reference reuse on a calibrated three-camera rig and, separately, a shared scheduler held fixed across numerical configurations. On-device actor execution does not establish learned physical scheduling.

Our contributions are: (1) a configuration linking language-selected targets, reference patches, and measured presets for reuse without semantic inference; (2) matched selection controls and reference tests distinguishing candidate loss, semantic substitution, and alignment failure; and (3) on-device commissioning and fixed-policy compatibility evaluation, retaining successful revisits and failed printed-target installations. We study handoffs between established clustering, matching, assignment, and policy optimization methods.

\section{Related Work}\label{sec:related}
\paragraph{Language-guided camera control}
OPUS and SCOPE combine language reasoning with camera tools~\cite{opus,scope}. EyeVLA learns language-conditioned PTZ actions~\cite{eyevla}; I-Perceive predicts viewpoints from language~\cite{iperceive}. We construct reusable configurations for stationary targets. Their published success rates address different tasks.

\paragraph{Representations for execution}
NLMap and VLMaps associate language with objects and spatial goals~\cite{nlmap,vlmaps}. Code as Policies, GenSwarm, and PRoC3S generate programs or constrained plans~\cite{codepolicies,genswarm,proc3s}. Neuro-symbolic commissioning also separates language-based design from verified execution~\cite{neurosymboliccommission}. PTZ landmark memories already preserve images and geometry~\cite{ptzmemory}. Rather than introducing image memory itself, we study whether a language-selected observation survives reference construction, alignment, and export. Camera-specific presets and patches retain this correspondence without a shared metric map. Unlike PTZ-Calib~\cite{ptzcalib}, we assume prior local calibration and use conventional visual feedback~\cite{servo}.

\paragraph{Selection and uncertainty}
Grounding DINO supplies observations~\cite{dino}; visual marking and relative reranking select alternatives~\cite{som,rerank}. We compare generative selection and SigLIP~2~\cite{siglip2} on identical crops. KnowNo calibrates help requests~\cite{knowno}; our structural checks have no equivalent guarantee. Semantic handoff studies similarly separate local completion from downstream usability~\cite{semantichandoff}.

\paragraph{Learned camera coordination}
HiT-MAC separates target assignment and tracking~\cite{hitmac}; MATE benchmarks multi-agent target coverage~\cite{mate}. Hierarchical PTZ control also uses graph-based camera--target allocation~\cite{ptzhrl}. Coordination, hierarchy, and pair scoring are therefore precedents. Our PPO component~\cite{ppo} studies fixed weights under a commissioned numerical contract; the comparisons isolate the value of scheduling under that contract, rather than claim a new state-of-the-art coordination algorithm.

\section{Problem Formulation}\label{sec:problem}
Let $\mathcal C$ be the cameras and $\mathcal L$ the requested targets, with descriptions $d_\ell$. Camera $c$ acquires images $I_{cn}$ and measured pan--tilt poses $\mathbf q_{cn}\in\mathbb R^2$. Here $n$ indexes scan frames. A nonsingular local calibration $M_c\in\mathbb R^{2\times2}$ maps angular offsets to pixel offsets at the configured focus, resolution, and zoom; $\mathcal Q_c\subset\mathbb R^2$ gives the permissible angles.

Commissioning produces
\begin{equation}
\mathcal D=\bigl(\mathcal R,\mathbf b,E,\{\mathcal Q_c\}_c,
\{\mathbf q^*_{cr},P_{cr}\}_{(c,r)\in E}\bigr),
\end{equation}
where $\mathcal R$ contains one identifier $r$ per request $\ell\in\mathcal L$, $\mathbf b$ records nonnegative priorities with positive sum, $E\subseteq\mathcal C\times\mathcal R$ retains camera--target pairs, $\mathbf q^*_{cr}$ is a measured preset, and $P_{cr}$ is its reference patch. Export requires each requested target to have a retained camera; removing a failed pair must not silently remove the request. A separate audit stores descriptions, choices, and failures. The runtime reads $\mathcal D$ without this semantic audit or a semantic-model endpoint.

We distinguish candidate availability, semantic correctness, physical alignment to the chosen reference, and reference agreement on a later visit. The last two do not imply the first two. We assume one distinguishable instance per description; retained reach is observed evidence, not exhaustive visibility.

Zero-shot commissioning means frozen pretrained weights, without target-specific training, labeled exemplars, or label-fitted decision thresholds. It permits prior calibration and rig-developed geometric rules. Descriptions, selected references, measured presets, and retained reach change with commissioning; model weights do not. A trained numerical policy is zero-shot with respect to a new target or layout only when its checkpoint and observation mapping remain fixed; it is not an untrained policy.

\section{Method}\label{sec:method}
\subsection{Discover and Consolidate Camera Views}
Cameras scan bounded grids with actuator readback (Fig.~\ref{fig:record}). Grounding DINO uses ``an object. an item. a piece of equipment.'' Descriptions enter only scoring. For detection center $\mathbf u$ and image center $\mathbf u_0$, the predicted centering angle is
\begin{equation}
\hat{\mathbf q}=\mathbf q_{cn}-M_c^{-1}(\mathbf u-\mathbf u_0).
\label{eq:angle}
\end{equation}
Under this local calibration, detections within 200 pixels of center seed clusters in confidence order, joining the first cluster strictly below $6^\circ$ on both axes and updating its mean. Peripheral detections join the nearest cluster at Manhattan distance below $18^\circ$ without shifting the mean. Retain at most eight clusters by observation count, each with at least two central boxes (not distinct frames).

Suppressing the camera index, let $\mathcal F_i$ be frames detecting cluster $i$ and $\mathcal V_i$ frames where its estimated center projects inside a 60-pixel image margin. Duplicate testing uses
\begin{equation}
p_i=\frac{|\mathcal F_i\cap \mathcal V_i|}{|\mathcal V_i|},\qquad
\rho_{ij}=\frac{|\mathcal F_i\cap \mathcal F_j|/|\mathcal V_i\cap \mathcal V_j|}{p_ip_j}.
\end{equation}
Set $p_i=0$ for empty $\mathcal V_i$. Evaluate and accept a pair only with per-axis separation at most $20^\circ$, at least eight joint opportunities, $p_ip_j>0.02$, and $\rho_{ij}<0.65$. This rig-developed heuristic is not an identity probability.

Complete link requires every cross-group pair to pass, minimizing maximum $\rho_{ij}$ among admissible merges. Support does not ensure identity. Representatives favor central, image-contained crops. Square side length is 1.25 times the median larger central-box dimension, clipped as needed and resized to $336\times336$. Groups outside camera limits are removed.

\subsection{Select and Review Targets}
Frozen SigLIP~2 Base/16 scores each crop and description at native 224-pixel input. For a camera with candidate set $\mathcal I$, $|\mathcal I|\geq|\mathcal L|$, scores $s_{\ell i}$ give
\begin{equation}
\pi^*=\arg\max_{\pi:\mathcal L\to\mathcal I\;\mathrm{injective}}\sum_{\ell\in\mathcal L}s_{\ell,\pi(\ell)}.
\label{eq:assignment}
\end{equation}
Permutations use a fixed tie order; independent argmax is the control. Insufficient candidates leave selection unresolved. Without a fitted threshold, zero-shot assignment can select a wrong candidate for an absent target.

Gemma~4 E2B~\cite{gemma4} (\texttt{q4\_0}, temperature zero, eight-token limit, four concurrent requests) compares every crop pair in both orders. Each valid LEFT/RIGHT response to the model-warehouse prompt contributes one vote. Cost is $LN(N-1)$ queries for $L=|\mathcal L|$ descriptions and $N=|\mathcal I|$ candidates, using identical crops/text to SigLIP.

The console accepts names/priorities. Missing candidates, exact ties, and independent/joint disagreement trigger review but do not detect all semantic errors. Review is default; automatic mode is explicit. Review supports replacement, withholding, or stopping; original choices persist. Declared operator/assistant/unspecified identity is unauthenticated. Unresolved jobs block configuration and patrol.

\subsection{Link Selected Views to Camera Presets}
\begin{figure*}[t]
\centering
\includegraphics[width=\textwidth]{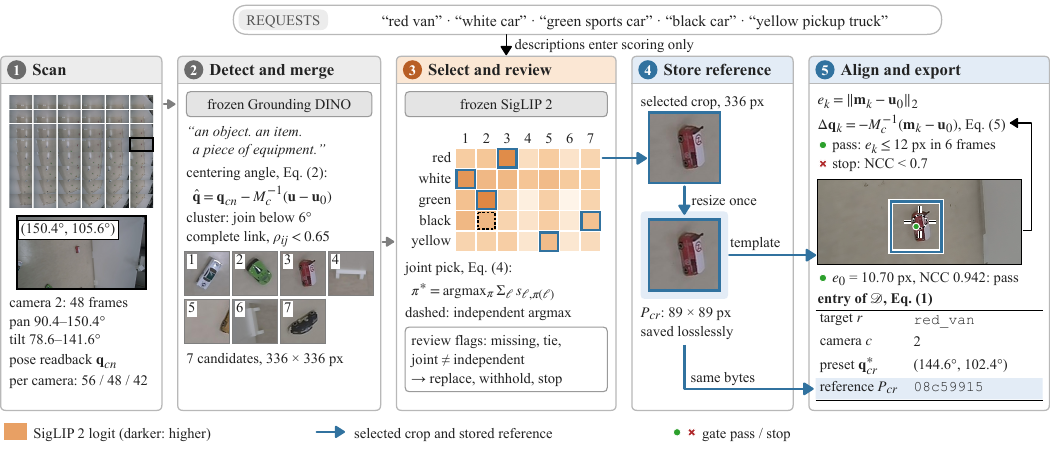}
\caption{\textbf{Commissioning turns a scan and a request into one entry of $\mathcal D$ (camera~2, red-van request).} (1)~The camera scans a bounded pan--tilt grid with pose readback; the black-framed frame, enlarged below, holds the red van. (2)~Frozen Grounding DINO detects with a generic prompt; detections become centering angles (Eq.~(\ref{eq:angle})), are clustered, and are merged by complete link into seven $336\times336$ candidates. (3)~Frozen SigLIP~2 scores each description against each candidate; descriptions enter only here. Blue frames: joint pick (Eq.~(\ref{eq:assignment})); dashed: independent pick where it differs. (4)~The selected crop is resized once and saved losslessly as $P_{cr}$. (5)~The same bytes serve as the alignment template and the exported reference; the measured pose after centering becomes the preset $\mathbf q^*_{cr}$, and the entry stores the target's identifier and the first digits of $P_{cr}$'s SHA-256. Open cross: image center $\mathbf u_0$; dashed ring: 12-pixel gate; green dot: matched patch center.}
\label{fig:record}
\end{figure*}

\begin{figure*}[!t]
\centering
\includegraphics[width=\textwidth]{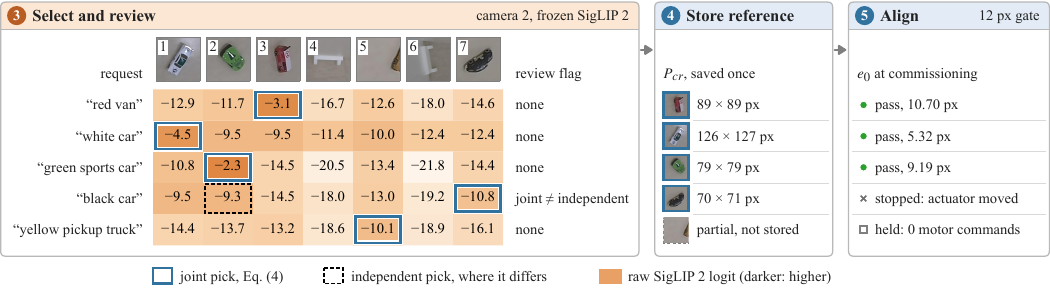}
\caption{\textbf{Request-to-save record on camera~2: stages 3--5 of Fig.~\ref{fig:record} for all five requests.} (3)~Raw SigLIP~2 logits (darker orange: higher) for five requests against the seven complete-link candidates of the frozen 146-frame scan; blue frames show the joint pick (Eq.~(\ref{eq:assignment})), the dashed frame the independent pick where it differs, which raises the review flag. (4)~Stored references $P_{cr}$; yellow's partial crop is not stored. (5)~Alignment at commissioning against the 12-pixel gate: red, white, and green pass; black stops before scoring because the actuator moved (gray cross); yellow is held with zero motor commands (hollow square). Identities remain provisional.}
\label{fig:console}
\end{figure*}

The crop is resized once to recorded native dimensions and saved losslessly (Fig.~\ref{fig:record}); alignment and export reuse this reference. Figure~\ref{fig:console} shows the request-to-save record on camera~2.

Readback-relative acquisition steps are bounded by $12^\circ$ pan and $9^\circ$ tilt. Position compensation adds 0.6 times angular residual, with at most six corrections, stopping within $0.4^\circ$ per axis. For matched patch center $\mathbf m_k$ at evaluated frame $k$, visual feedback uses
\begin{equation}
e_k=\|\mathbf m_k-\mathbf u_0\|_2,\qquad
\Delta\mathbf q_k=-M_c^{-1}(\mathbf m_k-\mathbf u_0).
\end{equation}
NCC below 0.7 or error above 110 pixels stops feedback. Visual corrections are bounded by $3^\circ$ per axis and stay within $5^\circ$ of the initial measured preset and hardware limits. Alignment requires $e_k\leq12$ within six evaluated frames. Evaluated images are saved before moving.

Finalization requires a finite measured pose, usable patch, passed alignment gate, and agreement with the last history entry. Export checks requested coverage. Revisits allow up to three bounded visual corrections. The color variant requires BGR correlation $\geq0.7$ at the existing grayscale peak, without reference reselection. This checks reference agreement.

\subsection{A Fixed Numerical Policy and Its Contract}\label{sec:policy}
Scheduling additionally needs normalized priorities $\beta_r=b_r/\sum_{j\in\mathcal R} b_j$, pair quality $w_{cr}\in[0,1]$, and transition times alongside presets/references. Active cameras require distinct reachable targets. We enumerate feasible assignments for $1\leq|\mathcal C|\leq|\mathcal R|\leq7$, with at most 512 assignments in generated graphs. Moving cameras retain their committed targets.

A shared two-layer, width-256 tanh network (Fig.~\ref{fig:policy_transfer}a) maps each 12-channel pair observation $\mathbf f_{cr,t}\in\mathbb R^{12}$ to scalar score $g_\theta(\mathbf f_{cr,t})$, with shared weights $\theta$. For target assignment $\mathbf a=(a_c)_{c\in\mathcal C}$, $a_c\in\mathcal R$, logits are
\begin{equation}
z_\theta(\mathbf a,t)=\sum_{c\in\mathcal C}g_\theta(\mathbf f_{c,a_c,t}),
\end{equation}
over feasible, commitment-preserving assignments. PPO and deployed argmax share this catalogue; ties follow enumeration order. Weights are shared across graph sizes.

The 12 channels are current assignment, observed target coverage, assigned fraction (including moving commitments, divided by $|\mathcal C|$), current-target visibility and its complement, previous-minus-current same-target visibility, quality, motion state, pair memory, $|\mathcal R|\beta_r$, candidate transit time, and remaining transit time. Visibility, its complement, and trend are broadcast across each camera's candidate pairs. The period is 0.1 seconds. Settled observations use EMA 0.3 only on consecutive same-target frames; pair memory $h_{cr}$ starts at 0.5, forgets toward an optimistic prior via $h_{cr}\leftarrow1-0.98(1-h_{cr})$ at each subsequent tick, then replaces settled-pair entries with delivered observations. Times are normalized by three seconds. Policy ticks never turn stale frames into new observations.

The simulator generates noisy observations from hidden visibility; true visibility is used in dynamics and reward. For $T$ ticks, undiscounted return is
\begin{equation}
\begin{aligned}
R=\sum_{t=0}^{T-1}\Bigl[&\sum_{r\in\mathcal R}\beta_r Q_{r,t}-0.4S_t\\
&-0.3\sum_{r\in\mathcal R}\beta_r\mathbf1[V_{r,t}<0.4]\Bigr].
\end{aligned}
\end{equation}
Here $t$ indexes ticks and $\mathbf1[\cdot]$ denotes the indicator. $Q_{r,t}$ and $V_{r,t}$ are maxima over settled cameras assigned to $r$ after the tick's decision, of $w_{cr}v_{cr,t}$ and true visibility $v_{cr,t}\in[0,1]$, respectively; both are zero if none is settled. $S_t$ counts switches initiated at tick $t$. Controllers receive causal observations; real cues require calibration. NCC is not visibility probability.

\section{Experiments}\label{sec:experiments}
We test fixture reference reuse and new car candidates, then compare matched selection and new-object failures. Fixed-policy transfer and device costs complete the evaluation. Table~\ref{tab:provenance} separates acquisitions from reuse. Letters identify preserved records, not independent datasets.

\subsection{Rig and Evaluation Units}
Three calibrated, fixed-zoom Jetson pan--tilt cameras observe a tabletop at $960\times540$. Initial miniatures are a forklift, blue pallet, and taped box (``drawer''), with colored distractors. Printed trials add a tank, electrical cabinet, scissor lift, then transformer.

Availability tests whether a correct candidate is retained; selection tests its identity. Physical silhouette verdicts test whether the requested object contains the frame center; residuals measure patch alignment. One human retrospectively labelled 39 distinct printed crops, transcribed from Korean by an assistant. Prior prediction exposure is unrecorded; other visual labels remain assistant-provisional. Repeated views and visits are correlated.

\begin{table}[t]
\caption{\textbf{Evidence units.} Reuse and development are retained explicitly.}
\label{tab:provenance}\centering\small
\begin{tabular}{@{}>{\raggedright\arraybackslash}p{.20\columnwidth}>{\raggedright\arraybackslash}p{.74\columnwidth}@{}}
\toprule Group & Physical acquisition and subsequent reuse \\\midrule
Archive & Nine runs, three rearrangements, evolving software (S1--S3). \\
Matched replay & Three camera-input sets (A--C); B/C share an intended layout. \\
Fresh setup & One new 146-image scan (E); two visible targets added using the same candidates (F). \\
Reference reuse & G uses F choices for new alignment and 30 visits; K reuses the artifact for 15 more visits. \\
Printed targets & Two 146-image scans, requesting three then four categories. Automatic selection fails. Assistant review reuses scan 2: nine configuration attempts, then stop; no patrol. \\
Toy cars & One 146-view scan with paired resolutions; stored candidates support bounded physical revisits and capture gates (Figs.~\ref{fig:record}--\ref{fig:car_failures}). \\
Device and control & Semantic replay (O); abstract graph training/tests and actual actor compatibility measured separately. \\
\bottomrule
\end{tabular}
\end{table}

Success is stage-specific. The preserved-reference trial configures 15/15 pairs and revisits them 30/30 times. Printed scans instead select 6/9 and 7/12 pairs correctly; the later assisted attempt passes 8/9 configuration gates and never reaches monitoring. These denominators must not be pooled into one system success rate.

\subsection{Can Requests Become Repeatable Physical Views?}
Nine archived runs across three rearrangements use unchanged descriptions in 26 camera records: 76/78 selections (27/27, 17/18, 32/33), including 8/9 and 9/9 immediately after documented moves. Repeats and software revisions remain included; this is not a held-out final-pipeline test.

A fresh 146-image run (56/48/42 per camera) yields 814 detections and 19 candidates. Both selectors choose 9/9 pairs; all export (mean residual 6.58 pixels, provisional positive frame verdicts). Adding two visible dome descriptions gives 15/15 choices on those same crops, without another acquisition.

The component-based reference initializer passes 10/11 attempted configurations, stopping on camera-2 drawer with four pairs unattempted; its failure image was not saved. The other cameras pass 20/20 revisits, while ten planned visits remain unattempted.

The repaired version reuses exact selected crops without rescanning or semantic inference, configuring 15/15 pairs (mean residual 5.21 pixels; range 1.00--9.34; NCC 0.933--0.995; one correction in 16 frames). Prepared/exported references are byte-identical; final silhouettes pass provisional inspection. Reference source, size, and centering changed together, so the repair's individual effects cannot be isolated.

Two later visits per pair pass 30/30 (mean residual 6.04 pixels; range 1.00--10.31; no corrections). Semantic workers are stopped; readback compensation remains active. Earlier preset-only visits passed 7/9 of 18 planned; bounded feedback later passed 18/18. These are installation-specific repeats, not continuous monitoring or physical learned control.

\subsection{Where Does the Handoff Fail?}
\paragraph{Candidate loss and forced selection}
Matched replay fixes observations, geometry, crops, bounds, and cap (Table~\ref{tab:consolidation}). Transitive single link loses four of 27 instances; complete link retains 27/27 in 58 candidates versus 68 without merging. Calculated generative queries fall 28.9\% (1,350 to 960), not measured runtime. Both selectors achieve 27/27 without merging or with complete link. Under single link, SigLIP selects the 23 available instances, but generative joint assignment displaces two forklifts. Complete link is an established rule; fresh and printed trials show no advantage over other mergers.

\begin{table}[t]
\caption{\textbf{Same-observation consolidation ablation, aggregated over nine camera inputs.} Both selectors use identical crops and descriptions. Labels are provisional; query counts are calculated, not latency measurements.}
\label{tab:consolidation}\centering\small
\begin{tabular}{@{}lrrrrr@{}}
\toprule & & Available & \multicolumn{2}{c}{Correct $\uparrow$} & Pairwise \\
Rule & Crops & $\uparrow$ & VLM & SigLIP & queries \\
\midrule
None & 68 & 27/27 & 27/27 & 27/27 & 1350 \\
Single & 56 & 23/27 & 21/27 & 23/27 & 888 \\
Complete & 58 & 27/27 & 27/27 & 27/27 & 960 \\
\bottomrule
\end{tabular}
\end{table}

In an archived failure, missing drawer and pallet candidates cause joint assignment to displace an available forklift. The three wrong physical views have NCC 0.999 and residuals 0.7, 0.7, and 6.5 pixels. A view can therefore pass alignment while failing the request.

\paragraph{Description content and rejection}
On fixed five-target crops, two attribute-preserving rewrites retain 15/15 joint choices but each gives 14/15 independently. Short visual descriptions retain all nine warehouse selections; task names yield 4/9 generative and 7/9 SigLIP choices. ``Drawer'' aliases a taped box. These controls concern identifying content, not general human-language robustness.

Development-fitted rejection controls also fail: binary VLM verification gives 72/195 false positives. Across request subsets of 90 candidate-deletion states, projecting a fixed full-vocabulary partial assignment reduces singleton false acceptance from 21/101 to 2/101, while correct acceptance falls from 97/97 to 95/97. This label-fitted replay enforces request consistency but does not establish physical absence or zero-shot rejection.

\paragraph{3D-printed industrial models}
We additionally test small 3D-printed equipment models, whose scale, surface appearance, and image size differ from full-scale factory equipment. We distinguish candidate availability from selection accuracy. With 146 new images and frozen models, human-labelled target availability is 7/9 and selection 6/9 across all mergers; no aiming follows. Camera 1 misranks a lift as pallet, camera 2 loses a lift at the two-central-box gate (19 boxes/11 frames, only one central), and camera 3 lacks a cabinet candidate. The eight-candidate cap removes none.

All 501 originals and 18 replays remain hash-verified. Post-hoc template/resolution checks leave 6/9; larger input recovers one lift proposal, no cabinet.

A second 146-image GUI acquisition adds the transformer with frozen models/thresholds: 17 complete-link candidates, 21 unique crops across mergers. Human labels give 9/12 availability. Of 12 pairs, seven are correct (all six tank/transformer pairs included), two misrank, and three lack candidates. The cabinet is wrong on all cameras despite a correct crop on one; three of four target categories are covered. None of five wrong emitted pairs triggers structural review. Automatic start remains disabled: zero aiming/corrections. This is a new acquisition in the same layout family.

Post-hoc averaging of raw SigLIP logits over four quarter-turn crop rotations, with frozen text and weights on Jetson, changes provisional selection from 6/9 to 7/9 and 7/12 to 8/12. Each fixes one lift ranking; later cabinet coverage remains absent. Original choices and subsequent assisted selections do not use this diagnosis.

A predeclared assistant follow-up reuses those crops: two substitutions and three withholds. Eight of nine attempted pairs pass reference gates (mean residual 5.93 pixels); camera-3 lift stops at NCC 0.567 below 0.7 despite a 3.61-pixel residual. All ten evaluated frames and 409 input hashes remain intact; no patrol follows. This tests assisted exception handling, not automatic recovery.

\begin{figure*}[t]
\centering
\includegraphics[width=\textwidth]{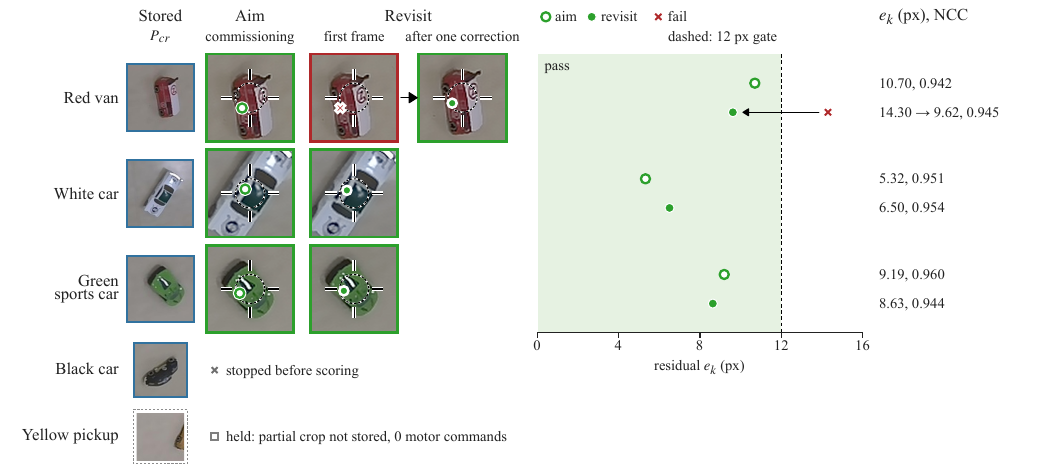}
\caption{\textbf{Recorded camera-2 returns.} Red, white, and green are each aimed at commissioning, moved away from, and revisited once. Windows show $72\times72$ pixels around the image center (open cross) with the 12-pixel gate (dashed ring) and the matched patch center (ring: aim; dot: revisit; cross: fail); frame green: pass, red: fail. Right: residual $e_k$ of every visit on one axis (pale green: inside the gate) and NCC. Red first fails at 14.30 pixels and passes at 9.62 pixels after one bounded local correction; white and green pass without correction. Black stops at aim before scoring because the actuator moved during capture (gray cross); yellow's partial crop (dashed gray frame) is not stored and is held with zero motor commands (hollow square). Results measure reference continuity, not semantic identity or learned-policy scheduling.}
\label{fig:car_failures}
\end{figure*}

\paragraph{New toy-car candidate handoff}
An additional full-grid acquisition retains 146 paired native $1920\times1080$ and detector $960\times540$ frames at the same 56/48/42 camera poses. Frozen weights, prompts, and thresholds yield complete-link pools of 6/7/6 candidates. Independent car identity labels are pending, so the physical follow-ons measure reference continuity only. On camera 2, red, white, and green candidate patches are each stored once, aimed, moved away from, and revisited once. White (6.5 pixels, NCC 0.954) and green (8.63 pixels, 0.944) pass uncorrected. Red first fails the 12-pixel centering gate at 14.30 pixels; one bounded local correction reaches 9.62 pixels and NCC 0.945. Black stops before scoring because the actuator moves during capture; a partial yellow crop is held with zero motor commands (Fig.~\ref{fig:car_failures}). Camera 1 red separately passes one later visit. No learned policy controls these physical tests.

\paragraph{Reference specificity}
Pairing the 30 preserved-reference revisit frames with all five camera-specific references yields 30 commanded and 120 other-reference comparisons. The joint grayscale NCC/centering gate accepts all commanded references and 8/120 others. A post-hoc color gate at the same grayscale peak, with unchanged cutoff 0.7, retains 30/30 and accepts 0/120 others.

A prospective follow-up freezes both gates before movement and reuses the artifact. All 15 physical visits pass with mean residual 6.68 pixels, color NCC 0.931--0.994, no visual corrections, and 243.15 seconds total. On the final frames, both gates accept 15/15 commanded references; grayscale accepts 3/60 others and color 0/60. Other objects can remain visible off center. This tests reference specificity, not physical removal, open-world absence, or semantic rejection.

\subsection{Does One Policy Work Across Numerical Configurations?}
The controller study uses newly generated abstract graphs and Markov visibility schedules, without rig images, object labels, or target names. Training covers $3\times3$, $3\times5$, $5\times5$, $5\times7$, $6\times7$, and $7\times7$ configurations. Quality, reach, priority, transit time, and observation noise vary. Each run uses 1,000 PPO updates, 2,048 episodes per update, horizon 240, four epochs, learning rate $3\cdot10^{-4}$, discount 0.99, GAE 0.95, and clip 0.2.

Validation uses two disjoint graphs per size and three noise levels, with 64 episodes per condition. For each seed, one checkpoint is selected by macro validation return and used unchanged for all test conditions. Test uses another two graphs per trained size and 256 episodes per condition. Observation noise is 0, 0.1, or 0.3; scale is 1 at zero noise and 0.85 otherwise, so these are joint observation conditions, not an isolated noise ablation. Stay, causal-memory matching, and a transit-aware belief heuristic receive the same causal observations, metadata, motion commitments, and exogenous episode tapes. They are internal baselines, not reproductions of published learned controllers.

\begin{table}[t]
\caption{\textbf{Original test: $36\times256$ episodes, 240 ticks each.} Quality/missing: priority-weighted per-tick values. Return/switches: per episode. Parentheses: training-seed sample SD.}
\label{tab:policy}\centering\small
\begin{tabular}{@{}lrrrr@{}}
\toprule Controller & Return $\uparrow$ & Quality $\uparrow$ & Missing $\downarrow$ & Switches $\downarrow$ \\ \midrule
Policy 101 & 108.33 & 0.545 & 0.288 & 4.31 \\
Policy 102 & 107.93 & 0.544 & 0.292 & 4.02 \\
Policy 103 & 107.06 & 0.543 & 0.289 & 6.21 \\
Policy 104 & 108.80 & 0.550 & 0.290 & 6.13 \\
Policy 105 & 108.23 & 0.545 & 0.286 & 5.18 \\
\midrule
Mean (SD) & \shortstack{108.07\\(0.64)} & \shortstack{0.546\\(0.003)} & \shortstack{0.289\\(0.003)} & \shortstack{5.17\\(1.01)} \\ \midrule
Memory & 104.32 & 0.539 & 0.294 & 9.40 \\
Transit & 102.57 & 0.520 & 0.297 & 2.09 \\
Stay & 100.74 & 0.511 & 0.305 & 0.00 \\
\bottomrule
\end{tabular}
\end{table}

A later validation-only search over six memory penalties and six transit horizons selects the original memory penalty 0.08 before loading test inputs. It was designed after the first tests, not preregistered with them.

\begin{figure*}[t]
\centering
\includegraphics[width=\textwidth]{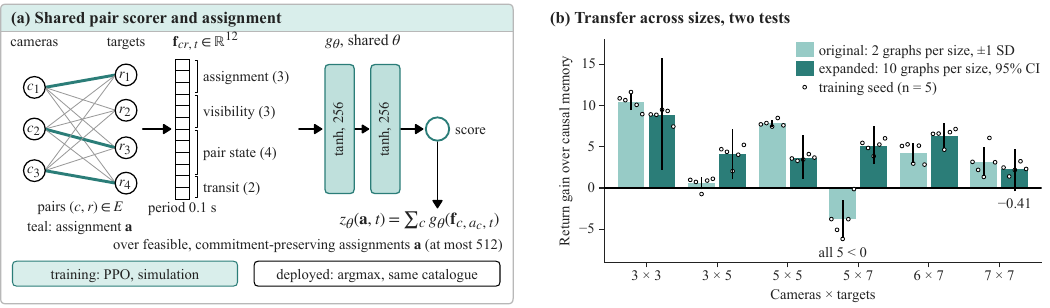}
\caption{\textbf{Fixed policy and its transfer across sizes.} (a)~One shared two-layer tanh network scores every camera--target pair from its 12-channel observation; an assignment's logit sums its pairs' scores over the feasible catalogue, sampled by PPO in simulation and maximized when deployed (Sec.~\ref{sec:policy}). The graph is schematic. (b)~Return gain over the causal-memory baseline per configuration size; dots: five training seeds. Light teal: original test (two graphs per size, training-seed SD; all five seeds lose at $5\times7$). Dark teal: expanded test (ten new graphs per size, pointwise 95\% seed/graph bootstrap intervals; the $7\times7$ interval includes zero). Graph instances and condition balance differ between the tests; these are abstract numerical tests.}
\label{fig:policy_transfer}
\end{figure*}

Five seeds average 108.07 (sample SD 0.64) versus memory's 104.32, but all five lose at $5\times7$ (Fig.~\ref{fig:policy_transfer}). The original test has only two graphs per size.

A frozen follow-up uses 60 new graphs (ten per size), crossing three noise levels and two scales: 360 conditions, 256 episodes each. The same five checkpoints and three baselines complete all conditions without retraining. Policy mean is 103.37 (seed SD 0.48) versus memory 98.32, transit 92.15, stay 84.78. Gains over memory span 2.32--8.81 across sizes. Five thousand seed/graph bootstrap replicates retain each graph's six conditions; pointwise 95\% intervals exclude zero at five sizes, but $7\times7$ remains inconclusive ($-0.41$ to $4.72$). The original $5\times7$ losses remain reported separately. Graph and condition balance changed jointly.

A separate 3080 ablation pairs 10- and 12-input policies, differing in the two explicit transit channels. With 10 to 12 inputs, returns are 107.52 to 107.76 for seed 101 and 106.86 to 109.50 for seed 102 (mean paired gain 1.44). Quality improves in both, but switches also increase. Both seeds and all 72 comparisons (36 per seed) are retained, without a strong uncertainty claim. Splits and baselines match; the different backend is not pooled with primary results.

The observation bridge matches 606 synthetic states (maximum feature difference $5.96\cdot10^{-8}$) and 600 actions. A predeclared checkpoint matches 448/448 Jetson fixture decisions across seven shapes. Four camera/target permutations and two paths preserve 3,584 unique-optimum decisions with zero score difference; ties agree as sets, although lexicographic selection changes in 1,539/1,792 controls. These are numerical fixtures, not physical trials.

\subsection{Device Cost and Operator Workflow}\label{sec:ondevice}
Frozen SigLIP~2 is evaluated on an 8 GB Orin Nano with local tokenization, image preprocessing, scoring, and assignment; no external model service or training is used. All 99 image tensors and text token IDs match the CPU comparison. FP32 reproduces every CPU independent/joint choice, with maximum logit difference below $10^{-4}$. FP16 retains all joint choices but changes one already-incorrect independent choice. Table~\ref{tab:ondevice} reports scoring costs separately from physical acquisition.

\begin{table}[t]
\caption{\textbf{Frozen SigLIP 2 on Jetson.} Complete-link joint-selection accuracy reuses A--C and F. Time covers warm preprocessing and scoring of F's 19 crops, excluding loading and assignment; peak is GPU allocator memory.}
\label{tab:ondevice}\centering\small
\begin{tabular}{@{}lcccc@{}}
\toprule
Precision & A--C $\uparrow$ & F $\uparrow$ & Time (s) $\downarrow$ & MiB $\downarrow$ \\
\midrule
FP32 & 27/27 & 15/15 & 1.218 & 1499 \\
FP16 & 27/27 & 15/15 & 0.296 & 789 \\
\bottomrule
\end{tabular}
\end{table}

FP32 loading takes 4.04 seconds; assignment adds 0.049 seconds to 1.218 seconds warm processing for 19 crops. A historical generative run takes 265.9 seconds/276 queries plus 127.66 seconds aiming; neither includes full scanning/preparation.

Jetson CPU actor/decoding median/p95 takes 0.552/0.571 ms at $3\times4$ and 1.771/1.795 ms at $7\times7$ (one BLAS thread, 300 calls/shape), excluding motion. Readback succeeds 120/120 at 10 Hz; twelve $3^\circ$ moves settle within $0.4^\circ$ in 0.623--2.809 seconds. These probes do not validate visual arrival.

An Argus-only probe records 600 frames/camera; median sensor-first-data ages are 19--21 ms on local clocks, with six skipped frame numbers on camera 3. Common-clock integration remains unvalidated.

The console covers request through monitoring (32 backend tests, three-width checks). The field trial stops after five assistant and zero operator reviews; raw audit corrects an older ``human interventions'' label. There is no human study. Monitoring remains weighted preset patrol.

\section{Discussion and Limitations}\label{sec:limitations}
Language-selected targets, reach, and priorities feed a fixed numerical scheduler; presets/references connect assignments to views. This motivates complementary physical and numerical tests. Reference agreement does not certify identity.

An intended factory use is repeated inspection of stationary transformers or tanks. Commissioning binds requests to camera-specific views for later reuse. Changed requests or invalid references require review; alignment alone cannot renew semantic confirmation.

The matched ablation shows that single link removes valid alternatives before ranking. Complete link retains the available targets with fewer candidates than no merging. Printed-target failures persist, motivating separate evaluation of candidate availability, semantic selection, and reference reuse.

Stationary miniatures, fixed zoom, and calibration do not establish factory deployment or moving-object tracking. Visits are correlated; printed labels have one annotator without documented blinding, others remain provisional. Review effort/intervention rates are unmeasured; color agreement cannot certify absence. Repairs need frozen independent evaluation.

Physical reference reuse does not establish learned scheduling. Cue calibration, frame clocks, arrival integration, and monitoring cost remain unresolved. All evaluated sizes and every expanded $3\times3$ reach structure (modulo relabeling) occur in each policy's training. Transfer concerns held-out graph instances, not unrestricted topologies or physical zero-shot control.

\section{Conclusion}\label{sec:conclusion}
Language-commissioned camera configurations support measured alignment, export, and 30 verified physical revisits without repeated semantic inference. Matched controls identify candidate loss, while printed trials show why alignment cannot replace semantic review. Five fixed policies separately transfer across numerical configurations with on-device execution. The next step is validating the physical scheduling interface under the same fixed-weight contract.

\bibliographystyle{IEEEtran}
\bibliography{references}
\end{document}